\documentclass[11pt]{article}
\usepackage[margin=1in]{geometry}
\usepackage[T1]{fontenc}
\usepackage{lmodern}
\usepackage{microtype}
\usepackage[hyphens]{url}
\usepackage{graphicx}
\usepackage[round]{natbib}
\usepackage{booktabs}
\usepackage{array}
\usepackage{algorithm}
\usepackage{algorithmic}

\usepackage{amsmath}
\usepackage{amssymb}
\usepackage{amsfonts}
\usepackage{mathtools}

\usepackage{amsthm}
\theoremstyle{plain}
\newtheorem{theorem}{Theorem}[section]
\newtheorem{proposition}[theorem]{Proposition}
\newtheorem{lemma}[theorem]{Lemma}
\newtheorem{corollary}[theorem]{Corollary}
\newtheorem*{theorem*}{Theorem}
\theoremstyle{definition}

\theoremstyle{remark}

\usepackage{tikz}
\usetikzlibrary{automata, positioning, arrows.meta, decorations.pathreplacing, calc}

\providecommand{\todo}[2][]{}

\newcommand{\mathSet}[1]{\{#1\}}
\newcommand{\naturals}{\mathbb{N}}

\newcommand{\prob}{\mathbb{P}}                          %
\newcommand{\dotcup}{\mathbin{\dot{\cup}}}

\newcommand{\accEncAlph}{\Sigma_\mathrm{acc}}
\newcommand{\langEncAlph}{\Sigma_\mathrm{lang}}
\newcommand{\languageOf}{\mathcal{L}}
\newcommand{\enc}[1]{\langle #1 \rangle}
\newcommand{\cc}[1]{\mathsf{#1}}
\newcommand{\bigO}{\mathcal{O}}

\newcommand{\WP}{\mathsf{WP}}
\newcommand{\acceptors}{A}
\newcommand{\semantics}{\ell}
\newcommand{\commonAcceptor}{a}
\newcommand{\paddedAcceptor}{\bar{\commonAcceptor}}
\newcommand{\instance}{I}
\newcommand{\commonInput}{w}
\newcommand{\turingMachine}[1]{\mathcal{#1}}
\newcommand{\commonCompLen}{R}

\newcommand{\commonBound}{f}
\newcommand{\derivedBound}{\hat{\commonBound}}

\newcommand{\exampleDFA}{DFA}
\newcommand{\exampleLTL}{LTL}

\newcommand{\examplePFA}{PFA}

\newcommand{\posExamples}{P}
\newcommand{\negExamples}{N}
\newcommand{\commonPosEx}{p}
\newcommand{\commonNegEx}{q}
\newcommand{\commonExample}{w}
\newcommand{\commonOutput}{o}

\newcommand{\accLen}{k}
\newcommand{\instanceLen}{n}

\newcommand{\commonTm}{\turingMachine{T}}

\newcommand{\wpTm}{\turingMachine{T}}
\newcommand{\lpTm}{\turingMachine{N}}

\newcommand{\sharedVar}{Q}
\newcommand{\inputVar}{P}
\newcommand{\accSymbolVar}{\alpha}

\newcommand{\blankSym}{\sqcup}
\newcommand{\accEncAlphPad}{\accEncAlph^{\blankSym}}
\newcommand{\learningFormula}{\psi}

\newcommand{\weight}[1]{\mathrm{wt}_{#1}}                        %
\newcommand{\accThreshold}{\theta}                     %
\newcommand{\accLang}[1]{\languageOf_{\ge \accThreshold}(#1)} %

\usepackage[colorlinks=true, linkcolor=blue!50!black, citecolor=blue!50!black, urlcolor=blue!50!black]{hyperref}

\title{A Meta Framework for Passive Learning}
\author{%
  Jan Corazza\textsuperscript{1,2}\quad
  Daniil Kaminskyi\textsuperscript{1,2}\quad
  Martin Zimmermann\textsuperscript{3}\quad
  Daniel Neider\textsuperscript{1,2}\\[1ex]
  \small\textsuperscript{1}Research Center Trustworthy Data Science, University Alliance Ruhr\\
  \small\textsuperscript{2}TU Dortmund University, Dortmund, Germany\\
  \small\textsuperscript{3}Aalborg University, Aalborg, Denmark\\[1ex]
  \small\texttt{\{jan.corazza, daniil.kaminskyi, daniel.neider\}@tu-dortmund.de}, \texttt{mzi@cs.aau.dk}}
\date{}

\begin{document}

\maketitle

\begin{abstract}
Passive learning, a type of grammatical inference, plays a prominent role in artificial intelligence, with applications ranging from synthesizing Linear Temporal Logic specifications for explainable AI to inferring deterministic finite automata that capture temporally extended reward signals in reinforcement learning.
Although algorithms for learning these models were largely developed in isolation and differ substantially, we show that they share a common foundation: they reduce passive learning to a series of Boolean satisfiability (SAT) problems of a common shape.
Building on this observation, we develop a unified meta framework for passive learning that converts any algorithm for a model's word problem (i.e., whether a model accepts or rejects a given input) into a SAT-based passive learning algorithm.
In addition, this construction lets us relate the computational complexity of a model's word problem directly to an upper bound on its passive learning problem.
To illustrate its usefulness, we show that our framework recovers known SAT encodings for DFAs, LTL formulas, and context-free grammars, and that it extends to probabilistic finite automata.
\end{abstract}

\section{Introduction}
\label{sec:introduction}

In his seminal paper, \citet{DBLP:journals/iandc/Gold78} proved that learning a deterministic finite automaton (DFA) from a sample of labeled words is $\cc{NP}$-complete.
This task is known today as passive learning: given positive examples, which the learned DFA must accept, and negative examples, which it must reject, find an automaton of a given size that is consistent with the sample.
Since Gold's result, passive learning has been extended to many other classes of acceptors and is increasingly deployed in artificial intelligence.
For instance, learned Linear Temporal Logic (LTL) specifications make the behavior of black-box systems explainable~\citep{DBLP:conf/aips/CamachoM19}, and learned finite-state machines structure temporally extended rewards in reinforcement learning~\citep{jirp}.

Although algorithms for different classes emerged independently, most rely on the same core reduction: they formulate the search for a consistent acceptor as a sequence of Boolean satisfiability (SAT) queries~\citep{DBLP:conf/icgi/HeuleV10,DBLP:conf/fmcad/NeiderG18}.
The propositional formula behind each query is a conjunction of two kinds of constraints.
A structural constraint describes the candidate acceptors of bounded size, so that every satisfying assignment produces a well-formed acceptor, while a consistency constraint forces the candidate to classify each example correctly.
For a DFA, the structural constraint specifies the transition function and the accepting states.
The consistency constraint tracks the run of the candidate on each example word, requiring the run on every positive word to end in an accepting state and the run on every negative word to end in a non-accepting state.
To the best of our knowledge, however, this shared core has never been made explicit, forcing each novel passive learning algorithm to be developed from scratch.

In this work, we unify these approaches into a single meta framework, parameterized by the word problem of a class of acceptors -- asking whether a given acceptor accepts a given word.
More specifically, given an algorithm that decides the word problem, we construct a nondeterministic Turing machine (NTM) that solves the learning problem by guessing an acceptor and invoking the word problem algorithm to verify it (Section~\ref{sec:decidability}).
This NTM construction establishes an asymptotic complexity transfer that directly maps the complexity of the word problem into upper bounds on learning.
Crucially, our framework yields upper bounds that are at least as tight as those obtained by brute-force acceptor enumeration, and it obtains them uniformly for every class with a decidable word problem.

By adapting the classical Cook--Levin construction, we then convert the learning NTM into a SAT-based learning algorithm (Section~\ref{sec:encoding}).
In practice, however, existing learning methods rely on encodings tailored to a particular class of acceptors instead of an encoding of the Turing machine.
Our framework guides the development of such tailored encodings, as it introduces two groups of constraints, one describing the acceptor class and the other deciding the word problem; we show, among others, that the known encodings for DFAs and LTL formulas follow this pattern (Section~\ref{sec:existing}).
Moreover, the word problem has been studied for far more classes of acceptors than passive learning, and our framework turns each word problem algorithm into a learning algorithm.
For context-free grammars, it derives the known SAT encoding from the classical CYK algorithm, together with upper bounds on the complexity of learning.
The generality of our framework also allows us to cover acceptor classes with nontrivial numerical parameters, such as probabilistic finite automata (Section~\ref{sec:extensions}).

\section{Passive Learning}
\label{sec:preliminaries}

A formal language is a set of words (strings) over an alphabet (a nonempty, finite set of symbols).
There are many different notions one may use to specify a formal language: automata, logical formulas, grammars, etc.
What these objects have in common is that they classify words as either belonging to the language or not.
Therefore, we refer to these formalisms collectively as \emph{acceptors}: a given word is either accepted or rejected depending on whether it belongs to the language or not, respectively.

We are interested in the passive learning problem for a fixed class of acceptors: given positive and negative examples, we want to find an acceptor of a given size that accepts the positive examples and rejects the negative ones.
We are concerned with the abstract version of this setting, where the exact class of acceptors, e.g., DFAs or context-free grammars, is specified as a parameter via its \emph{word problem}: given an acceptor and an input word, is the word accepted?
Note that a word problem is specific to a particular class of acceptors, and that the input for it includes both a concrete acceptor instance in this class and the input word one is querying.
At its heart, our unified passive learning framework transforms a Turing machine solving the word problem of a class of acceptors into one that solves the passive learning problem for this class.

In order to talk about abstract classes of acceptors, we do not work directly with mathematical objects such as automata and grammars.
Instead, we assume they are encoded as words over the alphabet $\accEncAlph$, which we fix throughout the paper.
For the sake of keeping our notation manageable, we also assume that all examples are given as words over the alphabet $\langEncAlph$ (which we also fix).
We write $\enc{o}$ for the encoding of an object $o$ and, for a set $S$ of objects, $\enc{S}$ for the encoding~$ \{\enc{o} : o \in S\}$ of the elements of $S$, and $\Sigma^\ast$ denotes the set of all finite words over the alphabet $\Sigma$.
A \emph{class of acceptors} is a tuple $(\acceptors, \semantics)$, where:
\begin{itemize}
  \item $\acceptors \subseteq \accEncAlph^\ast$ is a set of encodings of language acceptors, and
  \item $\semantics \colon \acceptors \to 2^{\langEncAlph^\ast}$ assigns semantics to each acceptor by mapping it to a language over $\langEncAlph$.
\end{itemize}
We write $\acceptors^{\le \accLen} \subseteq \acceptors$ for the set of all acceptor encodings of length at most $\accLen \in \naturals$.
The size bound thus limits the length of an encoding rather than the number of states, subformulas, or rules of an acceptor.
The difference matters for acceptors with numerical parameters, whose encoding length also counts bits of precision (Section~\ref{sec:extensions}).

An $(\acceptors, \semantics)$-learning instance is a triple $\instance=(\accLen, \posExamples, \negExamples)$, where $\accLen \in \naturals$ is a size bound and $\posExamples, \negExamples \subseteq \langEncAlph^\ast$ are disjoint finite sets of positive and negative examples, respectively.

A solution of the instance $\instance=(\accLen, \posExamples, \negExamples)$ is an encoding $\commonAcceptor \in \acceptors^{\le \accLen}$ of an acceptor such that
\begin{itemize}
  \item $\commonPosEx \in \posExamples \implies \commonPosEx \in \semantics(\commonAcceptor)$, and
  \item $\commonNegEx \in \negExamples \implies \commonNegEx \notin \semantics(\commonAcceptor)$.
\end{itemize}
We call $\instance$ a \emph{``yes'' instance} if it has a solution, and a \emph{``no'' instance} otherwise.
The \emph{$(\acceptors, \semantics)$-learning problem} is to determine whether a given instance $\instance$ is a ``yes'' instance and, if so, to return a solution $\commonAcceptor$.
Throughout the paper, we refer to this in general as the \emph{passive acceptor learning} (PAL) problem.

The size of an instance $\instance = (\accLen, \posExamples, \negExamples)$ is defined as the length of its encoding, $|\instance| \coloneqq |\enc{\instance}|$, and we write $\instanceLen \coloneqq |\instance|$ when the instance is clear from context.
We assume that the size bound $\accLen$ is encoded in unary, that every example is preceded by a separator symbol, and that the encoding includes at least three separator symbols.
Because of this, we have $\instanceLen \ge \accLen + 3 + \sum_{\commonExample \in \posExamples \cup \negExamples} |\commonExample|$ and $\instanceLen \ge |\posExamples| + |\negExamples|$.
These conventions only simplify the asymptotic analysis: they guarantee that every query to the word problem, consisting of an acceptor encoding of length at most $\accLen$, one example, and three further symbols, is no longer than the instance itself.
We also use $n$ to denote the size of inputs in general, not just for PAL.

\section{\texorpdfstring{Complexity of \boldmath$(\acceptors, \semantics)$-Learning}{Complexity of (A, l)-Learning}}
\label{sec:decidability}

This section contains the core of our framework: any algorithm for the word problem of a class of acceptors yields an algorithm for learning in that class.

The main interface of our method is the word problem underlying a particular class of acceptors, which we formalize next.
To allow one to construct a single, uniform Turing machine for this problem (one which works for all acceptors in a class), we make the acceptor encoding part of the input to this problem.

The \emph{word problem} for a class $(\acceptors, \semantics)$ of acceptors is defined as the language (over the alphabet $\accEncAlph \dotcup \{\#,0,1\} \dotcup \langEncAlph$)
\begin{equation}
  \begin{aligned}
     & \WP(\acceptors, \semantics) = \bigl\{\overbrace{\commonAcceptor}^{\substack{\text{acceptor}                                                                                \\\text{encoding}}} \# \overbrace{\commonExample}^{\text{input}} \# \overbrace{\commonOutput}^{\substack{\text{desired}\\\text{output}}} : \\
     & \qquad \commonAcceptor \in \acceptors,\, \commonOutput \in \{0, 1\}, \text{ and } \commonExample \in \semantics(\commonAcceptor) \Leftrightarrow \commonOutput = 1\bigr\}.
  \end{aligned}
\end{equation}

Encoding the expected classification $\commonOutput$ into the query lets us check negative examples in the same way as positive ones.
Without it, verifying that an acceptor rejects a word would require deciding the complement of the word problem, which a nondeterministic machine is not known to achieve within the same time bound.
With it, both checks are queries to the same language, so our results apply to nondeterministic word problem algorithms as well.

Besides allowing us to check whether an acceptor accepts a word (Proposition~\ref{prop:wp-implies-decidability}, Item~\ref{item:decidability-two}), this definition also lets us ask whether a word $\commonAcceptor$ encodes an acceptor in $\acceptors$ at all (Item~\ref{item:decidability-one}).

\begin{proposition}
  \label{prop:wp-implies-decidability}
  Let $(\acceptors, \semantics)$ be a class of acceptors.
  Then for every $\commonAcceptor \in \accEncAlph^\ast$ and $\commonExample \in \langEncAlph^\ast$:
  \begin{enumerate}
    \item $\commonAcceptor \in \acceptors$ if and only if at least one of $\commonAcceptor\#\varepsilon\#0$ and $\commonAcceptor\#\varepsilon\#1$ belongs to $\WP(\acceptors, \semantics)$; \label{item:decidability-one}
    \item if $\commonAcceptor \in \acceptors$, then $\commonExample \in \semantics(\commonAcceptor)$ if and only if $\commonAcceptor\#\commonExample\#1 \in \WP(\acceptors, \semantics)$, and $\commonExample \notin \semantics(\commonAcceptor)$ if and only if $\commonAcceptor\#\commonExample\#0 \in \WP(\acceptors, \semantics)$. \label{item:decidability-two}
  \end{enumerate}
\end{proposition}
\begin{proof}
  For Item~\ref{item:decidability-one}, if $\commonAcceptor \in \acceptors$, then $\commonAcceptor\#\varepsilon\#\commonOutput \in \WP(\acceptors, \semantics)$ for the bit $\commonOutput$ with $\commonOutput = 1 \iff \varepsilon \in \semantics(\commonAcceptor)$, and conversely the definition admits neither word unless $\commonAcceptor \in \acceptors$.
  For Item~\ref{item:decidability-two}, assuming $\commonAcceptor \in \acceptors$ reduces the definition to $\commonAcceptor\#\commonExample\#\commonOutput \in \WP(\acceptors, \semantics) \iff \bigl(\commonExample \in \semantics(\commonAcceptor) \iff \commonOutput = 1\bigr)$.
\end{proof}

We now show that a Turing machine $\wpTm$ deciding $\WP(\acceptors, \semantics)$ yields a nondeterministic Turing machine (NTM) that solves the $(\acceptors, \semantics)$-learning problem.
It guesses a candidate $\commonAcceptor$ and then verifies two things:
\begin{enumerate}
  \item that $\commonAcceptor \in \acceptors$, by querying $\wpTm$ on $\commonAcceptor\#\varepsilon\#\commonOutput$ for a nondeterministically guessed bit $\commonOutput \in \mathSet{0, 1}$ (Proposition~\ref{prop:wp-implies-decidability}, Item~\ref{item:decidability-one}), and\footnote{This step is necessary because, if the sample is empty, it provides no words that can verify whether the guessed candidate is a valid acceptor encoding.}
  \item that $\commonAcceptor$ is consistent with each example of the instance (using Item~\ref{item:decidability-two}).
\end{enumerate}

\begin{proposition}
  \label{prop:learning-machine}
  Let $\wpTm$ be a Turing machine deciding $\WP(\acceptors, \semantics)$.
  Then there exists an NTM $\lpTm$ that, on input $\enc{\instance}$ for an $(\acceptors, \semantics)$-learning instance $\instance = (\accLen, \posExamples, \negExamples)$,
  \begin{itemize}
    \item has an accepting computation if and only if $\instance$ is a ``yes'' instance, and
    \item leaves a solution $\commonAcceptor \in \acceptors^{\le \accLen}$ of $\instance$ on its output tape in every accepting computation.
  \end{itemize}
\end{proposition}

\begin{algorithm}[h]
  \caption{Pseudocode for $\lpTm$}
  \label{alg:learning-machine}
  \begin{algorithmic}[1]
    \STATE \label{line:learn-guess-hypothesis} Guess a word $\commonAcceptor \in \accEncAlph^{\le \accLen}$ on the output tape.
    \STATE \label{line:learn-check-membership} Guess an output bit $\commonOutput \in \{0, 1\}$, simulate $\wpTm$ on $\commonAcceptor\#\varepsilon\#\commonOutput$, and reject if the simulated computation rejects.
    \FOR{each $\commonPosEx \in \posExamples$} \label{line:learn-check-positive-examples}
    \STATE Simulate $\wpTm$ on input $\commonAcceptor\#\commonPosEx\#1$ and reject if the simulated computation rejects.
    \ENDFOR
    \FOR{each $\commonNegEx \in \negExamples$} \label{line:learn-check-negative-examples}
    \STATE Simulate $\wpTm$ on input $\commonAcceptor\#\commonNegEx\#0$ and reject if the simulated computation rejects.
    \ENDFOR
    \STATE \label{line:learn-accept} Accept.
  \end{algorithmic}
\end{algorithm}
\begin{proof}
  Algorithm~\ref{alg:learning-machine} gives the pseudocode for $\lpTm$.
  Every computation of $\lpTm$ halts: Line~\ref{line:learn-guess-hypothesis} writes at most $\accLen$ symbols, both loops are finite, and every simulation of $\wpTm$ halts because $\wpTm$ decides $\WP(\acceptors, \semantics)$.

  Let $\instance$ be a ``yes'' instance and let $\commonAcceptor \in \acceptors^{\le \accLen}$ be a solution of it.
  By Proposition~\ref{prop:wp-implies-decidability}, the word $\commonAcceptor\#\varepsilon\#\commonOutput$ belongs to $\WP(\acceptors, \semantics)$ for one of $\commonOutput \in \{0,1\}$, as do $\commonAcceptor\#\commonPosEx\#1$ for every $\commonPosEx \in \posExamples$ and $\commonAcceptor\#\commonNegEx\#0$ for every $\commonNegEx \in \negExamples$.
  The computation of $\lpTm$ that guesses this $\commonAcceptor$ and this $\commonOutput$, and that follows an accepting computation of $\wpTm$ in each simulation, therefore accepts and leaves $\commonAcceptor$ on the output tape.

  Conversely, consider an accepting computation of $\lpTm$.
  Every simulation on it accepted, so each queried word belongs to $\WP(\acceptors, \semantics)$.
  By Proposition~\ref{prop:wp-implies-decidability}, the query of Line~\ref{line:learn-check-membership} gives $\commonAcceptor \in \acceptors$, the queries of the first loop give $\commonPosEx \in \semantics(\commonAcceptor)$ for all $\commonPosEx \in \posExamples$, and those of the second give $\commonNegEx \notin \semantics(\commonAcceptor)$ for all $\commonNegEx \in \negExamples$.
  Hence the guessed $\commonAcceptor \in \acceptors^{\le \accLen}$ is a solution of $\instance$, and no computation accepts if $\instance$ is a ``no'' instance.
\end{proof}

Schematically, the NTM $\lpTm$ accepts exactly when it can realize the conjunction
\begin{equation}
  \label{eq:learning-formula-sketch}
  \begin{aligned}
    \instance = (\accLen, \posExamples, \negExamples) \xrightarrow{\text{guess } \commonAcceptor} {} & \bigl(\wpTm(\commonAcceptor\#\varepsilon\#0) \lor \wpTm(\commonAcceptor\#\varepsilon\#1)\bigr) \\
                                                                                                     & {} \land \bigwedge_{\commonPosEx \in \posExamples} \wpTm(\commonAcceptor\#\commonPosEx\#1)     \\
                                                                                                     & {} \land \bigwedge_{\commonNegEx \in \negExamples} \wpTm(\commonAcceptor\#\commonNegEx\#0).
  \end{aligned}
\end{equation}
Section~\ref{sec:complexity} analyzes the resources that $\lpTm$ consumes, and Section~\ref{sec:encoding} turns this sketch into a propositional formula, which yields a practical algorithm for learning.

\subsection{Complexity}
\label{sec:complexity}

We now analyze the computational complexity of the passive learning problem in terms of the number of steps (time) and tape cells (space) required to run the algorithm on a Turing machine.
Given a function $\commonBound \colon \naturals \to \naturals$, we write $\cc{DTIME}(\commonBound(n))$ and $\cc{NTIME}(\commonBound(n))$ for the classes of problems decidable by a deterministic and a nondeterministic Turing machine, respectively, in $\bigO(\commonBound(n))$ steps, where $n$ stands for the length of an input instance.
Similarly, $\cc{DSPACE}(\commonBound(n))$ and $\cc{NSPACE}(\commonBound(n))$ refer to problems decidable using $\bigO(\commonBound(n))$ cells on a deterministic and a nondeterministic machine, respectively.
When stating space complexity, we assume that the machine has a read-only input tape and a read-write work tape, and measure the cells on the work tape only.
We measure both in the worst case, that is, we take the maximum over all input instances of length $\instanceLen$ and over all computations, of which a nondeterministic machine may have multiple.
Common complexity classes include $\cc{P} \coloneqq \cup_{j \in \naturals} \cc{DTIME}(n^j)$, $\cc{NP} \coloneqq \cup_{j \in \naturals} \cc{NTIME}(n^j)$, and $\cc{EXPTIME} \coloneqq \cup_{j \in \naturals} \cc{DTIME}(2^{n^j})$.

Theorem~\ref{thm:complexity-transfer} is our main result.
It turns the guess-and-check argument behind classical $\cc{NP}$ membership proofs into a uniform statement: a time or space bound on the word problem of a class yields a corresponding bound on learning in that class, without a separate proof for each class.
\begin{theorem}[Complexity Transfer]
  \label{thm:complexity-transfer}
  Let $\commonBound \colon \naturals \to \naturals$ be monotone and $\commonBound(n) \ge 1$ for all $n \in \naturals$.
  \begin{enumerate}
    \item Let $\commonBound(n) \ge n$ for all $n \in \naturals$. If $\WP(\acceptors, \semantics) \in \cc{DTIME}(\commonBound(n))$ or $\WP(\acceptors, \semantics) \in \cc{NTIME}(\commonBound(n))$, then the $(\acceptors, \semantics)$-learning problem is in
          \[
            \cc{NTIME}\bigl(n \cdot \commonBound(n)\bigr).
          \]\label{item:complexity-one}
    \item If $\WP(\acceptors, \semantics) \in \cc{DSPACE}(\commonBound(n))$ or $\WP(\acceptors, \semantics) \in \cc{NSPACE}(\commonBound(n))$, then the $(\acceptors, \semantics)$-learning problem is in
          \[
            \cc{NSPACE}\bigl(n + \commonBound(n)\bigr).
          \]\label{item:complexity-two}
  \end{enumerate}
\end{theorem}
\begin{proof}
  Choose a machine $\wpTm$ witnessing the assumed bound for $\WP(\acceptors, \semantics)$ and count the steps and cells that $\lpTm$ uses on an input instance $\instance = (\accLen, \posExamples, \negExamples)$ of size $\instanceLen \coloneqq |\instance|$.
  Every word $\lpTm$ queries has the form $\commonAcceptor\#\commonExample\#\commonOutput$ with $|\commonAcceptor| \le \accLen$ and $\commonExample \in \posExamples \cup \negExamples \cup \mathSet{\varepsilon}$, so its length is at most $\accLen + |\commonExample| + 3 \le \instanceLen$ (Section~\ref{sec:preliminaries}).
  Because $\commonBound$ is monotone, each simulation of $\wpTm$ takes $\bigO(\commonBound(\instanceLen))$ steps under the hypothesis of Item~\ref{item:complexity-one}, and uses $\bigO(\commonBound(\instanceLen))$ cells of the work tape under the hypothesis of Item~\ref{item:complexity-two}.

  For the time complexity (Item~\ref{item:complexity-one}), Line~\ref{line:learn-guess-hypothesis} takes at most $\accLen \le \instanceLen$ steps.
  The remaining lines require $|\posExamples| + |\negExamples| + 1 \le \instanceLen + 1$ queries, and each of them costs $\bigO(\instanceLen)$ steps to write down and $\bigO(\commonBound(\instanceLen))$ steps to simulate.
  Since $\commonBound(\instanceLen) \ge \instanceLen$, this sums up to $\bigO(\instanceLen \cdot \commonBound(\instanceLen))$ steps.

  For the space complexity (Item~\ref{item:complexity-two}), the word guessed in Line~\ref{line:learn-guess-hypothesis} occupies at most $\accLen \le \instanceLen$ cells.
  The simulations then reuse the same $\bigO(\instanceLen)$ cells to hold their query and the same $\bigO(\commonBound(\instanceLen))$ cells for the work tape of $\wpTm$, which yields $\bigO(\instanceLen + \commonBound(\instanceLen))$ cells in total.
\end{proof}
The hypothesis $\commonBound(n) \ge n$ of Item~\ref{item:complexity-one} holds for every machine that reads its whole input, and hence for every time bound we use below.
By Savitch's theorem~\citep{savitch}, the space bound of Item~\ref{item:complexity-two} also gives the deterministic upper bound $\cc{DSPACE}\bigl((n + \commonBound(n))^2\bigr)$.

Section~\ref{sec:encoding} reduces passive acceptor learning to SAT.
A common approach in the existing literature is to exhaustively enumerate all candidate encodings and check each of them against the sample.
Such algorithms have been proposed for learning LTL formulas~\citep{ltl_robotics}, including implementations optimized for GPUs~\citep{ltl_gpu}.
Enumeration inspects $2^{\bigO(\accLen)}$ candidates, so it yields an exponential running time even when the word problem is solvable in polynomial time, a case in which Theorem~\ref{thm:complexity-transfer} places learning in $\cc{NP}$ instead.

\section{SAT Encoding}
\label{sec:encoding}

To turn the resource bounds of Section~\ref{sec:complexity} into a concrete algorithm, we apply the Cook--Levin theorem~\citep{cook, levin}: given a bound on the length of the computations of a Turing machine, it encodes them as a formula of propositional logic whose satisfying assignments correspond to the accepting computations.
A SAT solver then finds a satisfying assignment for the formula if and only if an accepting computation of the given length exists.

\begin{theorem*}[Cook--Levin]
  Let $\commonTm$ be a Turing machine over $\Sigma$, $\commonInput \in \Sigma^\ast$ an input, and $\commonCompLen \in \naturals$ a computation length.
  Then one can construct a Boolean formula $\varphi_{\commonTm, \commonInput, \commonCompLen}$ such that:
  \begin{itemize}
    \item $\varphi_{\commonTm, \commonInput, \commonCompLen}$ is satisfiable if and only if $\commonTm$ has an accepting computation of length at most $\commonCompLen$ on input $\commonInput$;
    \item $\varphi_{\commonTm, \commonInput, \commonCompLen}$ uses $\bigO(|\enc{\commonTm}| \cdot (|\commonInput| + \commonCompLen + 1)^2)$ variables and has size $|\enc{\commonTm}|^{\bigO(1)} \cdot (|\commonInput| + \commonCompLen + 1)^2$.
  \end{itemize}
\end{theorem*}

Applying this theorem to the learning TM $\lpTm$ requires a bound $\commonCompLen$ on the length of the computation to encode, which Section~\ref{sec:complexity} does not provide because it works with asymptotic bounds that elide constant factors.
We therefore assume throughout this section that the word problem TM $\wpTm$ comes with a function $\commonBound$ such that $\wpTm$ takes no more than $\commonBound(\instanceLen)$ steps on any input of length $\instanceLen$.
Even such a strict bound is not sufficient, because Theorem~\ref{thm:complexity-transfer} maps it to an \emph{asymptotic} bound on the learning problem, and hence again to no explicit computation length for $\lpTm$.

For this reason, we do not encode the computation of $\lpTm$ on an input $\enc{\instance}$ at all.
Instead, we apply the Cook--Levin encoding to $\wpTm$ once for each query of the sketch~(\ref{eq:learning-formula-sketch}) and join the resulting formulas into a larger conjunction, which mimics the operation of $\lpTm$ without specifying its exact time or space used.
A SAT solver then finds a satisfying assignment for this conjunction, from which one recovers a solution of $\instance$.
We treat time bounds first and reduce space bounds to them at the end of this section.

\paragraph{Learning Formula}
What the sketch~(\ref{eq:learning-formula-sketch}) leaves open is the connection between the informal ``guess $\commonAcceptor$'' step and predicates such as $\wpTm(\commonAcceptor\#\commonPosEx\#1)$, which stand in for the Cook--Levin encodings of the individual word problem computations.
Because the conjunction holds one such encoding per query, all of them must read the same acceptor encoding $\commonAcceptor$, which is guessed only once.
We therefore introduce shared propositional variables $\sharedVar^i_\accSymbolVar$, where $i \in [1\,..\,k]$ and $\accSymbolVar \in \accEncAlphPad \coloneqq \accEncAlph \dotcup \mathSet{\blankSym}$, and let $\sharedVar^i_\accSymbolVar$ be true if and only if the $i$th symbol of the guess is $\accSymbolVar$.
The blank symbol $\blankSym$ pads guesses shorter than $\accLen$, so that $\wpTm$ receives the padded query $\paddedAcceptor\#\commonExample\#\commonOutput$, where $\paddedAcceptor = \commonAcceptor\blankSym^{\accLen - |\commonAcceptor|}$, in place of $\commonAcceptor\#\commonExample\#\commonOutput$.
We assume that $\wpTm$ accepts the padded query if and only if $\commonAcceptor\#\commonExample\#\commonOutput \in \WP(\acceptors, \semantics)$, which any decider achieves by skipping the blank segment in place, at no cost in space.
Distinct encodings would otherwise use the same variable names, so we take their remaining variables to be disjoint and call them private.
We write $\wpTm(\sharedVar ; v)$, where $v = \#\commonExample\#\commonOutput$, for the encoding obtained in this way, and refer the reader to Appendix~\ref{sec:learning-formula-details} for its construction.

Given a learning instance $\instance=(\accLen, \posExamples, \negExamples)$, the corresponding word problem TM $\wpTm$, and a bound $\commonBound$ on the length of the computations to encode, we now write down the learning formula $\learningFormula_\instance^{\wpTm, \commonBound}$, which encodes the solutions of $\instance$ and may be given to a SAT solver.
\begin{subequations}
  \label{eq:learning-formula}
  \begin{align}
    \learningFormula_\instance^{\wpTm, \commonBound} \coloneqq{} & \bigwedge_{i=1}^{\accLen} \bigvee_{\accSymbolVar \in \accEncAlphPad} \Bigl(\sharedVar^{i}_{\accSymbolVar} \land \bigwedge_{\beta \in \accEncAlphPad \setminus \mathSet{\accSymbolVar}} \lnot \sharedVar^{i}_{\beta}\Bigr) \label{eq:lf-guess} \\
                                                                 & \land \bigwedge_{i=1}^{\accLen-1} \bigl(\sharedVar^{i}_{\blankSym} \rightarrow \sharedVar^{i+1}_{\blankSym}\bigr) \label{eq:lf-pad}                                                                                                           \\
                                                                 & \land \bigl(\wpTm(\sharedVar ; \#\varepsilon\#0) \lor \wpTm(\sharedVar ; \#\varepsilon\#1)\bigr) \label{eq:lf-valid}                                                                                                                          \\
                                                                 & \land \bigwedge_{\commonPosEx \in \posExamples} \wpTm(\sharedVar ; \#\commonPosEx\#1) \label{eq:lf-pos}                                                                                                                                       \\
                                                                 & \land \bigwedge_{\commonNegEx \in \negExamples} \wpTm(\sharedVar ; \#\commonNegEx\#0). \label{eq:lf-neg}
  \end{align}
\end{subequations}
Conjuncts~(\ref{eq:lf-guess}) and~(\ref{eq:lf-pad}) replace the informal ``guess $\commonAcceptor$'' step: (\ref{eq:lf-guess}) states that every cell of the shared input segment contains exactly one symbol, and (\ref{eq:lf-pad}) confines blanks to a suffix, so any satisfying assignment of the variables $\sharedVar$ encodes a padded word $\commonAcceptor\blankSym^{\accLen-|\commonAcceptor|}$ for a unique $\commonAcceptor \in \accEncAlph^{\le \accLen}$.
Conjunct~(\ref{eq:lf-valid}) verifies that this $\commonAcceptor$ is a valid acceptor encoding, i.e., $\commonAcceptor \in \acceptors$ (Proposition~\ref{prop:wp-implies-decidability}, Item~\ref{item:decidability-one}), and Conjuncts~(\ref{eq:lf-pos}) and~(\ref{eq:lf-neg}) verify that $\commonAcceptor$ is consistent with the positive and the negative examples, respectively (Item~\ref{item:decidability-two}).
Since all conjuncts constrain the same shared variables $\sharedVar$, every word problem invocation is evaluated on the same guessed acceptor, and a solution $\commonAcceptor$ of $\instance$ can be read off the variables $\sharedVar$ in any satisfying assignment.

The correctness of the learning formula rests on one property of its word problem subformulas: fixing the shared variables so that they encode a concrete padded word makes $\wpTm(\sharedVar ; v)$ equivalent to an ordinary Cook--Levin encoding of the corresponding query, and it therefore inherits all properties guaranteed by the Cook--Levin theorem.
We state and prove this technical result as Lemma~\ref{lem:fixing-variables-precise} in Appendix~\ref{sec:learning-formula-details}.

Theorem~\ref{thm:encoding-time} proves that the learning formula is correct and bounds its size.
While Section~\ref{sec:decidability} treats the decidability and the complexity of learning in general, this result brings our meta framework closer to how PAL is solved in practice.

\begin{theorem}[Time-Bounded Encoding]
  \label{thm:encoding-time}
  Let $(\acceptors, \semantics)$ be a class of acceptors and let $\commonBound \colon \naturals \to \naturals$ be monotone and $\commonBound(\instanceLen) \ge 1$ for all $\instanceLen \in \naturals$.
  Let $\wpTm$ be a Turing machine deciding $\WP(\acceptors, \semantics)$ such that every input of length $\instanceLen$ accepted by $\wpTm$ is accepted by some computation of length at most $\commonBound(\instanceLen)$.
  Then for every learning instance $\instance = (\accLen, \posExamples, \negExamples)$ of size $\instanceLen$, the learning formula $\learningFormula_\instance^{\wpTm, \commonBound}$
  \begin{itemize}
    \item is satisfiable if and only if $\instance$ is a ``yes'' instance of the $(\acceptors, \semantics)$-learning problem;
    \item forces, in any satisfying assignment, the shared variables $\sharedVar$ to encode a padded word $\commonAcceptor\blankSym^{\accLen - |\commonAcceptor|}$ such that stripping the blank suffix yields a solution $\commonAcceptor \in \acceptors^{\le \accLen}$ of $\instance$;
    \item uses $\bigO\bigl(\instanceLen \cdot (\instanceLen + \commonBound(\instanceLen) + 1)^2\bigr)$ variables and has size $\bigO\bigl(\instanceLen \cdot (\instanceLen + \commonBound(\instanceLen) + 1)^2\bigr)$.
  \end{itemize}
\end{theorem}

\begin{proof}
  Consider an assignment of the shared variables $\sharedVar$ that satisfies Conjuncts~(\ref{eq:lf-guess}) and~(\ref{eq:lf-pad}), and let $\paddedAcceptor = \commonAcceptor\blankSym^{\accLen - |\commonAcceptor|}$ be the padded word it encodes.
  Under it, the subformula $\wpTm(\sharedVar ; \#\commonExample\#\commonOutput)$ is satisfiable by an assignment of its private variables if and only if $\wpTm$ has an accepting computation of length at most $\commonBound(\accLen + |\commonExample| + 3)$ on the query $\paddedAcceptor\#\commonExample\#\commonOutput$, which is of length $\accLen + |\commonExample| + 3$ (Lemma~\ref{lem:fixing-variables-precise}).
  By assumption, this is the case if and only if $\wpTm$ accepts that query, and hence if and only if $\commonAcceptor\#\commonExample\#\commonOutput \in \WP(\acceptors, \semantics)$.

  Suppose first that $\instance$ is a ``yes'' instance and let $\commonAcceptor$ be a solution.
  Assign the shared variables so that they encode $\commonAcceptor\blankSym^{\accLen - |\commonAcceptor|}$, satisfying Conjuncts~(\ref{eq:lf-guess}) and~(\ref{eq:lf-pad}).
  By Proposition~\ref{prop:wp-implies-decidability}, every word queried in Conjuncts~(\ref{eq:lf-pos}) and~(\ref{eq:lf-neg}), as well as the word $\commonAcceptor\#\varepsilon\#\commonOutput$ for exactly one $\commonOutput \in \mathSet{0, 1}$ in Conjunct~(\ref{eq:lf-valid}), belongs to $\WP(\acceptors, \semantics)$.
  The corresponding subformulas are then satisfiable and, since the private variables of distinct subformulas are disjoint, these assignments combine into a satisfying assignment of $\learningFormula_\instance^{\wpTm, \commonBound}$ (the private variables of the remaining disjunct of Conjunct~(\ref{eq:lf-valid}) may be set arbitrarily).

  Conversely, consider any satisfying assignment.
  Conjuncts~(\ref{eq:lf-guess}) and~(\ref{eq:lf-pad}) force the shared variables to encode $\paddedAcceptor = \commonAcceptor\blankSym^{\accLen - |\commonAcceptor|}$ for a unique $\commonAcceptor \in \accEncAlph^{\le \accLen}$, and every satisfied subformula puts its query in $\WP(\acceptors, \semantics)$.
  The satisfied disjunct of Conjunct~(\ref{eq:lf-valid}) then yields $\commonAcceptor \in \acceptors$ (Proposition~\ref{prop:wp-implies-decidability}, Item~\ref{item:decidability-one}), and Conjuncts~(\ref{eq:lf-pos}) and~(\ref{eq:lf-neg}) yield consistency with the examples (Item~\ref{item:decidability-two}), so $\commonAcceptor$ is a solution of $\instance$.
  In particular, if $\instance$ is a ``no'' instance, then no satisfying assignment exists.

  For the size bounds, Section~\ref{sec:preliminaries} gives $\accLen + |\commonExample| + 3 \le \instanceLen$ for every example $\commonExample \in \posExamples \cup \negExamples$, so every subformula encodes computations of length at most $\commonBound(\instanceLen)$ on inputs of length at most $\instanceLen$ by monotonicity.
  Therefore, the number of variables and the size of each subformula are bounded by $\bigO\bigl((\instanceLen + \commonBound(\instanceLen) + 1)^2\bigr)$, the absorbed factors $\bigO(|\enc{\wpTm}|)$ and $|\enc{\wpTm}|^{\bigO(1)}$ being constant because $\wpTm$ is fixed.
  There are $|\posExamples| + |\negExamples| + 2 \le \instanceLen + 2$ subformulas, and Conjuncts~(\ref{eq:lf-guess}) and~(\ref{eq:lf-pad}) contribute $\bigO(\accLen)$ further variables and size, which yields the claimed bounds.
\end{proof}

Besides avoiding the need for an explicit resource bound for the learning TM $\lpTm$, the modular formula is also smaller than a monolithic encoding of $\lpTm$: computations of $\lpTm$ execute $|\posExamples| + |\negExamples| + 1$ word problem simulations in sequence and thus reach lengths of order $\instanceLen \cdot \commonBound(\instanceLen)$, so applying the Cook--Levin theorem to $\lpTm$ directly would yield a formula of size $\bigO\bigl((\instanceLen \cdot \commonBound(\instanceLen))^2\bigr)$.
Whenever $\commonBound(\instanceLen) \ge \instanceLen$, this exceeds the size of the learning formula by a factor of $\instanceLen$.

\paragraph{Space-Bounded Word Problems}
Word problems often come with natural bounds on the number of used cells rather than a time bound.
The word problem for DFAs, for instance, is decidable in logarithmic space (Section~\ref{sec:dfa}).
The learning formula, however, is parameterized by a bound on the length of the computations to encode.
We derive such a bound from a space bound by counting configurations.

\begin{corollary}[Space-Bounded Encoding]
  \label{cor:encoding-space}
  Let $(\acceptors, \semantics)$ be a class of acceptors and let $\commonBound \colon \naturals \to \naturals$ be monotone and $\commonBound(\instanceLen) \ge 1$ for all $\instanceLen \in \naturals$.
  Let $\wpTm$ be a Turing machine deciding $\WP(\acceptors, \semantics)$ with state set $Q_{\wpTm}$ and tape alphabet $\Gamma_{\wpTm}$, using at most $\commonBound(\instanceLen)$ cells of its work tape on every input of length $\instanceLen$, and define
  \[
    \derivedBound(\instanceLen) \coloneqq |Q_{\wpTm}| \cdot (\instanceLen + 1) \cdot (\commonBound(\instanceLen)+1) \cdot |\Gamma_{\wpTm}|^{\commonBound(\instanceLen)}.
  \]
  Then Theorem~\ref{thm:encoding-time} applies to $\wpTm$ and $\derivedBound$: the learning formula $\learningFormula_\instance^{\wpTm, \derivedBound}$ is satisfiable if and only if $\instance$ is a ``yes'' instance, a solution of $\instance$ can be read off the shared variables of any satisfying assignment, and the formula uses $2^{\bigO(\commonBound(\instanceLen) + \log \instanceLen)}$ variables and has size $2^{\bigO(\commonBound(\instanceLen) + \log \instanceLen)}$.
\end{corollary}
\begin{proof}
  A shortest accepting computation of $\wpTm$ visits no configuration twice, because cutting out the segment between two occurrences would yield a shorter accepting computation.
  Its length is therefore at most the number of configurations available on an input of length $\instanceLen$, which $\derivedBound(\instanceLen)$ bounds: a configuration consists of a state ($|Q_{\wpTm}|$ choices), a position of the input head (at most $\instanceLen + 1$ choices), a position of the work head (at most $\commonBound(\instanceLen) + 1$ choices), and the contents of the work tape (at most $|\Gamma_{\wpTm}|^{\commonBound(\instanceLen)}$ choices).
  Hence every input of length $\instanceLen$ accepted by $\wpTm$ is accepted by some computation of length at most $\derivedBound(\instanceLen)$.
  Moreover, $\derivedBound(\instanceLen) \ge 1$ for all $\instanceLen \in \naturals$, and $\derivedBound$ is monotone because $\commonBound$ is, so Theorem~\ref{thm:encoding-time} applies with $\derivedBound$ in place of $\commonBound$.
  Its size bounds lie in $2^{\bigO(\commonBound(\instanceLen) + \log \instanceLen)}$ because $\instanceLen \cdot (\instanceLen + \derivedBound(\instanceLen) + 1)^2$ does.
\end{proof}

The parameters $|Q_{\wpTm}|$ and $|\Gamma_{\wpTm}|$ of the derived bound $\derivedBound$ are read off the given machine $\wpTm$, so an implementation can compute $\derivedBound$ and construct the learning formula.
This is another benefit of encoding the word problem machine rather than the learning machine: bounding the length of $\lpTm$'s computations by counting configurations would involve the corresponding parameters of a machine that Proposition~\ref{prop:learning-machine} constructs only implicitly.

Since the exponent in Corollary~\ref{cor:encoding-space} is $\bigO(\commonBound(\instanceLen) + \log \instanceLen)$, the encoding is polynomial in $|\instance|$ whenever the word problem is decided in logarithmic space.
This holds for DFAs (Section~\ref{sec:dfa}), so the SAT encoding of DFA learning has polynomial size in our framework.

\section{Relation to Existing SAT-based Algorithms}
\label{sec:existing}
Our framework subsumes many independently developed passive learning algorithms, as they reduce the search for a consistent acceptor to a series of Boolean satisfiability queries.
However, whereas the learning formula~(\ref{eq:learning-formula}) encodes the full computation of a Turing machine, established learning algorithms avoid this overhead and use SAT encodings tailored to their specific class of acceptors.
In this section, we show this for two prominent classes: deterministic finite automata (DFAs) and Linear Temporal Logic (LTL) formulas.
Because both word problems are solvable in polynomial time, the complexity transfer from Theorem~\ref{thm:complexity-transfer} recovers the matching $\cc{NP}$ upper bounds.

\subsection{Deterministic Finite Automata}
\label{sec:dfa}

Passive DFA learning has been studied extensively, and the established algorithms reduce the search for a minimal consistent DFA to finding a satisfying assignment for a constraint formula using a SAT or SMT solver~\citep{DBLP:conf/icgi/HeuleV10,DBLP:conf/nfm/NeiderJ13}.
They fix the number $m$ of states in advance and, if no DFA with $m$ states is consistent with the sample, repeat the search with $m + 1$ states.
The encoding represents the prospective DFA by propositional variables $d_{q, a, q'}$ and $\mathit{acc}_q$ over the states $q_0, \dots, q_{m-1}$, where $q_0$ is initial: $d_{q, a, q'}$ is true if the automaton moves from state $q$ to state $q'$ on reading symbol $a$, and $\mathit{acc}_q$ is true if state $q$ is accepting.
We view this encoding as an instantiation of our learning formula~(\ref{eq:learning-formula}), where the variables $d_{q, a, q'}$ and $\mathit{acc}_q$ replace the shared variables $\sharedVar$.
In addition, the algorithms require exactly one variable $d_{q, a, q'}$ to be true for each state $q$ and symbol $a$, taking the place of Conjuncts~(\ref{eq:lf-guess})--(\ref{eq:lf-valid}) and ensuring determinism of the transitions.

The core of the encoding is the run of the automaton on the examples, which replaces the simulation of a Turing machine in Conjuncts~(\ref{eq:lf-pos}) and~(\ref{eq:lf-neg}).
For every prefix $u$ of an example, the algorithms introduce variables $x_{u, q}$, where $x_{u, q}$ is true if the run of the automaton on $u$ ends in state $q$.
The run starts in the initial state, so $x_{\varepsilon, q_0}$ holds, and every transition extends it by one symbol:
\begin{equation}
  \label{eq:dfa-run}
  \bigwedge_{ua \in \mathrm{Pref}} \; \bigwedge_{q, q'} \bigl(x_{u, q} \land d_{q, a, q'}\bigr) \rightarrow x_{ua, q'},
\end{equation}
where $\mathrm{Pref}$ is the set of prefixes of all examples, $u$ ranges over words, and $a$ over symbols.
Constraint~(\ref{eq:dfa-run}) computes the run step by step: whenever the run on $u$ is in state $q$ and the structural variables place a transition from $q$ to $q'$ on $a$, the run on $ua$ is in state $q'$.
The remaining constraints fix the classification of each example $\commonExample$: $x_{\commonExample, q} \rightarrow \mathit{acc}_q$ for a positive example, as in Conjunct~(\ref{eq:lf-pos}), and $x_{\commonExample, q} \rightarrow \lnot \mathit{acc}_q$ for a negative one, mirroring Conjunct~(\ref{eq:lf-neg}).
Since words with a common prefix share their run variables, the encoding checks all examples on a single prefix tree, whereas our generic learning formula checks each example individually.

The word problem for DFAs, i.e., whether $\commonAcceptor$ accepts a word $\commonExample$, is solvable in time $\bigO(|\commonAcceptor| \cdot |\commonExample|)$, the product of the encoding length $|\commonAcceptor|$ and the word length $|\commonExample|$: an algorithm tracks the current state while reading the word and finds each transition by scanning the encoded automaton once.
In a learning instance of length $\instanceLen$, a guessed automaton satisfies $|\commonAcceptor| \le \accLen \le \instanceLen$ and every example has length $|\commonExample| \le \instanceLen$, which places the simulation in $\bigO(\instanceLen^2)$ time.
Checking that $\commonAcceptor$ encodes a total and deterministic transition function stays within this bound, so $\WP_{\exampleDFA} \in \cc{DTIME}(\instanceLen^2)$.
Theorem~\ref{thm:complexity-transfer} then places the upper bound of DFA learning in $\cc{NTIME}(\instanceLen^3)$, matching the NP membership known in the literature~\citep{DBLP:journals/iandc/Gold78}.
The simulation also runs in logarithmic space: the machine stores pointers to the current state in the encoding and to the current input position, and it finds each transition by comparing state names symbol by symbol.
Hence $\WP_{\exampleDFA} \in \cc{DSPACE}(\log \instanceLen)$, and Theorem~\ref{thm:complexity-transfer} places DFA learning in $\cc{NSPACE}(\instanceLen)$.

A separate family of DFA learning algorithms reduces the prefix tree acceptor built from the sample by merging its states~\citep{rpni, edsm}.
These algorithms run in polynomial time and do not guarantee the size of their output, which places them outside our framework.
By the result of \citet{DBLP:journals/jacm/PittW93}, no polynomial-time algorithm can give such a guarantee unless $\cc{P} = \cc{NP}$, since a minimal consistent DFA cannot be approximated within any polynomial factor.

\subsection{Linear Temporal Logic}
\label{sec:ltl}

Established methods for passive LTL learning search for a formula with a given number $s$ of distinct subformulas and solve one satisfiability query per value of $s$, increasing $s$ until a query becomes satisfiable~\citep{DBLP:conf/fmcad/NeiderG18, DBLP:conf/ijcai/0002FN20}.
These algorithms represent the prospective formula by its syntax DAG, whose $s$ nodes are its distinct subformulas: a node labeled with an atomic proposition is a leaf, whereas a node labeled with a Boolean or temporal operator has the nodes of its operands as children.
To encode such a DAG, they introduce propositional variables $x_{i, \lambda}$, $l_{i, j}$, and $r_{i, j}$: $x_{i, \lambda}$ is true if node $i$ carries the label (an operator or an atomic proposition) $\lambda$, and $l_{i, j}$ (respectively $r_{i, j}$) is true if node $j$ is the left (right) child of node $i$.
In addition, the algorithms require exactly one label per node, exactly one left and one right child per inner node, and children $j < i$ of every node $i$, taking the place of Conjuncts~(\ref{eq:lf-guess})--(\ref{eq:lf-valid}) and ensuring that every satisfying assignment encodes a well-formed syntax DAG.

The algorithms also introduce, for each example $\commonExample$ separately, variables $y^{\commonExample}_{i, t}$ that correspond to the word problem subformulas in Conjuncts~(\ref{eq:lf-pos}) and~(\ref{eq:lf-neg}): a variable $y^{\commonExample}_{i, t}$ is true if the suffix of $\commonExample$ starting at position $t$ satisfies the subformula rooted at node $i$.
Constraints link these variables to the structural ones and propagate the truth values along the syntax DAG according to the semantics of the label of each node.
For the disjunction, for instance, they read
\begin{equation}
  \label{eq:ltl-or}
  \bigwedge_{\substack{1 < i \le s \\ 1 \le j, j' < i}} \Bigl[ \bigl(x_{i, \lor} \land l_{i, j} \land r_{i, j'}\bigr) \rightarrow \bigwedge_{0 \le t < |\commonExample|} \bigl(y^{\commonExample}_{i, t} \leftrightarrow y^{\commonExample}_{j, t} \lor y^{\commonExample}_{j', t}\bigr) \Bigr],
\end{equation}
so that, whenever the structural variables place a disjunction at node $i$ with children $j$ and $j'$, the value of node $i$ at every position of $\commonExample$ becomes the disjunction of the values of its children at that position, while every other assignment of the structural variables makes the left-hand side vacuous.
The constraints for the temporal operators follow a similar pattern, where the value at position $t$ is tied to the values of the children at later positions of $\commonExample$.
The remaining constraints fix the classification of each example at the root of the syntax DAG: $y^{\commonExample}_{s, 0}$ is asserted for a positive example, as in Conjunct~(\ref{eq:lf-pos}), and negated for a negative one, mirroring Conjunct~(\ref{eq:lf-neg}).

The word problem for LTL, i.e., whether a formula $\varphi$ holds on a word $\commonExample$, is the path checking problem, solvable in bilinear time $\bigO(|\commonExample| \cdot s)$, the product of the word length $|\commonExample|$ and the number $s$ of distinct subformulas~\citep{DBLP:conf/concur/MarkeyS03}.
In a learning instance $\instance = (\accLen, \posExamples, \negExamples)$ of length $\instanceLen = |\enc{\instance}|$, a guessed formula satisfies $s \le |\enc{\varphi}| \le \accLen \le \instanceLen$ and every example has length $|\commonExample| \le \instanceLen$, placing the word problem in $\bigO(\instanceLen^2)$ time, that is, $\WP_{\exampleLTL} \in \cc{DTIME}(\instanceLen^2)$.
Theorem~\ref{thm:complexity-transfer} then places the upper bound of LTL learning in $\cc{NTIME}(\instanceLen^3)$, matching the NP membership known in the literature~\citep{DBLP:conf/icgi/FijalkowL21}.\footnote{\citet[Proposition~7]{DBLP:conf/stacs/BordaisN025} show that the LTL learning decision problem is in deterministic logarithmic space when temporal operators are unary and the total number of binary Boolean operator occurrences is bounded by a fixed constant.}

\section{Application to Further Classes of Acceptors}
\label{sec:extensions}

Our framework reduces learning to the word problem, which brings two benefits for the design of learning algorithms for new classes of acceptors.
First, it lets us think of learning through the acceptance procedure: written in propositional logic, an algorithm that decides whether an acceptor accepts a word gets transformed into a learning algorithm for the whole class.
Second, it measures an acceptor by the length of its encoding, which requires no notion of size specific to the class and lets this length divide freely between the components of an acceptor, such as its states and the precision of its probabilities.
We illustrate the first benefit with context-free grammars and the second with probabilistic finite automata.

The encodings of Section~\ref{sec:existing} follow a pattern that carries over to other classes.
Given an algorithm for the word problem, we introduce variables for the choices that describe a candidate acceptor and, for every example, variables for the intermediate results that the algorithm computes on it.
Every step of the algorithm becomes a constraint that ties these results to the candidate, as~(\ref{eq:dfa-run}) does for a transition and~(\ref{eq:ltl-or}) for a disjunction, and the final result on each example is fixed to its label.
Because the encoding translates the algorithm line by line, it can be checked against the algorithm step by step, its size follows the work that the algorithm performs, and Theorem~\ref{thm:complexity-transfer} bounds the complexity of learning through the same algorithm.

\subsection{Context-Free Grammars}
Most learning algorithms for context-free grammars (CFGs) target restricted subclasses, such as reversible or substitutable languages~\citep{DBLP:journals/iandc/Sakakibara92, DBLP:journals/jmlr/ClarkE07}.
For general grammars in Chomsky normal form, \citet{imada2009learning} designed a SAT encoding whose variables state that a nonterminal derives an infix of an example.
Our framework obtains this encoding from the textbook algorithm for the word problem alone.
The Cocke--Younger--Kasami (CYK) algorithm~\citep{cyk_textbook} decides whether a grammar generates a word by computing, for every infix of the word, the set of nonterminals that derive it.
Written in propositional logic, its two cases become the two constraints of the encoding: a nonterminal derives a single symbol if the grammar contains the matching terminal rule, and it derives a longer infix if some binary rule splits the infix into two parts derived by the nonterminals on its right-hand side (Appendix~\ref{sec:cfg}).
The same algorithm also yields complexity bounds for the learning problem: CYK places the word problem in $\cc{DTIME}(\instanceLen^4)$ and hence CFG learning in $\cc{NTIME}(\instanceLen^5)$, and replacing CYK by the algorithm of \citet{DBLP:journals/jcss/Valiant75} lowers the latter to $\cc{NTIME}(\instanceLen^{\omega+2})$, where $\omega < 2.372$ is the matrix multiplication exponent.

\subsection{Probabilistic Finite Automata}
For the classes treated so far, the length of an acceptor encoding grows with the number of its parts, such as the number of states for DFAs, the number of subformulas for LTL, and the number of rules for context-free grammars.
Because our framework measures an acceptor by the length of its encoding and not by a count of parts specific to its class, it also covers acceptors whose size lies partly in numerical parameters.
A probabilistic finite automaton (PFA) moves between its states with rational probabilities and accepts a word if the probability of ending in an accepting state reaches a rational threshold.
Its encoding length counts both its states and the precision bits of these numbers.

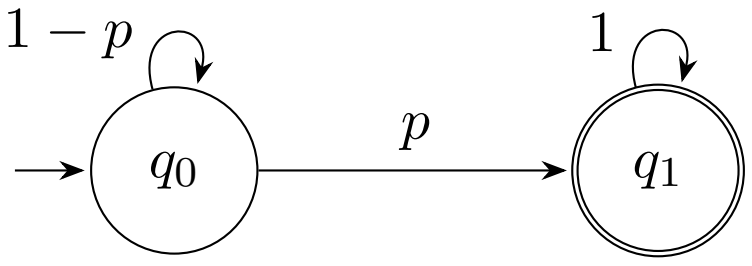
\begin{figure}[t]
  \centering
  \begin{tikzpicture}[->, >=Stealth, shorten >=1pt, auto, on grid,
      node distance=3.2cm, every state/.style={minimum size=1.1cm},
      every loop/.style={looseness=4}, initial text=]
    \node[state, initial]   (q0) {$q_0$};
    \node[state, accepting] (q1) [right=of q0] {$q_1$};
    \path
    (q0) edge [loop above] node[left, xshift=-4pt] {$1 - p$} ()
    edge              node {$p$}     (q1)
    (q1) edge [loop above] node[left, xshift=-4pt] {$1$}     ();
  \end{tikzpicture}
  \caption{The two-state PFA $\mathcal{A}$ over $\Sigma = \mathSet{a}$.
    The initial state $q_0$ is rejecting and the absorbing state $q_1$ is accepting.
    Each symbol moves the automaton from $q_0$ to $q_1$ with probability $p$.
    The automaton assigns $a^n$ the weight $\weight{\mathcal{A}}(a^n) = 1 - (1 - p)^n$ and accepts $a^n$ once this weight reaches the threshold $\accThreshold$.}
  \label{fig:pfa}
\end{figure}

In Appendix~\ref{sec:pfa-succinctness}, we give a family of languages for which precision is more expressive than states.
Every NFA for the language $L_N = \mathSet{a^n : n \ge N}$ needs $N+1$ states, whereas the two-state PFA of Figure~\ref{fig:pfa} recognizes it with an encoding of length $\bigO(\log N)$, provided that its probabilities have the right precision.
Our framework expresses such acceptors naturally, because it bounds the total length of an encoding and leaves open how this length divides between states and precision.

To apply Theorem~\ref{thm:complexity-transfer} to PFAs, it suffices to bound the complexity of their word problem.
This problem amounts to an iterated product of integer matrices of polynomial size, followed by a comparison with the threshold.
It therefore lies in $\cc{P}$ and in $\cc{NC}^2 \subseteq \cc{DSPACE}(\log^2 \instanceLen)$, and the theorem places PFA learning in $\cc{NP}$ and in $\cc{NSPACE}(\instanceLen)$ (Appendix~\ref{sec:pfa-complexity}).
Translating the word problem algorithm also yields an encoding: for a fixed number of states and fixed bit widths, the run of the automaton on an example becomes exact integer arithmetic on the bits of the distribution over its states.
\section{Related Meta Learning Approaches}
\label{sec:related}

The work most closely related to ours is the meta theorem for decidable learning by \citet{enumeration_meta_theorem}, who express the word problem as an evaluator in a dedicated language, Facet.
The evaluator traverses the syntax tree of the candidate acceptor using memory that depends on the example but not on the size of the acceptor, and compiles, for every example, into a tree automaton that accepts exactly the acceptors classifying this example correctly.
An emptiness test on the product of these automata and a grammar automaton then synthesizes a consistent acceptor or reports that none exists.
Their approach admits only classes in which the consistent acceptors for an example form a regular tree language, whereas ours admits any class with a decidable word problem.
The two results also answer different questions: theirs decides learnability without a bound on the size of the acceptor, whereas ours fixes a size bound and places the resulting problem in a complexity class.

Syntax-guided synthesis (SyGuS)~\citep{alur2013sygus} offers a similar interface from the side of program synthesis.
A SyGuS problem consists of a grammar of candidate programs and a specification that the program must satisfy; for passive learning, the grammar describes the acceptors and the specification is the sample, which is how \citet{arif2020syslite} learn past-time LTL formulas.
Semantics-guided synthesis~\citep{kim2021semgus} additionally lets the user define the semantics of the grammar, which then plays the role of our word problem.
These frameworks are designed to solve synthesis problems and say nothing about how hard a given problem is.
Our framework is complementary: it bounds the complexity of learning through the complexity of the word problem.

\section{Future Work}
\label{sec:future}
We outline three main directions for future work.
First, our framework could be instantiated for acceptors over non-linear structures, such as trees.
In principle, our results already apply to such domains by encoding structured objects as words, and it remains to provide concrete encodings.
Second, the framework could be extended from languages to multi-valued functions, as computed by transducers.
In this setting, the output $\commonOutput$ of the word problem ranges over a finite domain rather than $\mathSet{0, 1}$, the semantics $\semantics$ maps an acceptor to a function from words to outputs, and a sample consists of input-output pairs.
Third, it would be valuable to extend our complexity transfer theorem (Theorem~\ref{thm:complexity-transfer}) to non-sequential complexity classes, such as circuit complexity.
A gap of this kind already appears for LTL: \citet{DBLP:conf/icalp/KuhtzF09} have shown that LTL path checking is highly parallelizable, placing it in the circuit-complexity class $\cc{AC}^1(\cc{logDCFL})$, whereas Theorem~\ref{thm:complexity-transfer} transfers only sequential time and space bounds.

\bibliographystyle{plainnat}
\bibliography{references}

\appendix
\section{Construction of the Word Problem Subformulas}
\label{sec:learning-formula-details}

In Section~\ref{sec:encoding}, we write $\wpTm(\sharedVar ; v)$ for the propositional formula that encodes the computation of the word problem Turing machine $\wpTm$ on the query built from the shared segment $\sharedVar$ and a concrete suffix $v = \#\commonExample\#\commonOutput$.
This appendix describes how we construct the formula and proves the property on which the proof of Theorem~\ref{thm:encoding-time} relies: once the shared variables are fixed to a concrete guess, $\wpTm(\sharedVar ; v)$ constrains its remaining variables exactly as the standard Cook--Levin encoding of the resulting query does.
The subformula is therefore satisfiable if and only if $\wpTm$ accepts that query within the prescribed number of steps, and it satisfies the size bounds of the Cook--Levin theorem.
We recall the notation of that section, modify the Cook--Levin encoding so that the cells that hold the guess become unconstrained, and replace the freed variables by the shared variables.

The learning formula~(\ref{eq:learning-formula}) guesses an acceptor encoding $\commonAcceptor \in \accEncAlph^{\le \accLen}$, where $\accEncAlph$ is the acceptor encoding alphabet and $\accLen$ is the size bound of the learning instance.
The blank symbol $\blankSym$ pads the guess to the word $\paddedAcceptor = \commonAcceptor\blankSym^{\accLen - |\commonAcceptor|}$ of length exactly $\accLen$ over the alphabet $\accEncAlphPad = \accEncAlph \dotcup \mathSet{\blankSym}$.
The shared variables $\sharedVar^i_\accSymbolVar$, for $i \in [1 \,..\, \accLen]$ and $\accSymbolVar \in \accEncAlphPad$, hold this padded guess: $\sharedVar^i_\accSymbolVar$ is true if and only if the $i$-th symbol of $\paddedAcceptor$ is $\accSymbolVar$.
Finally, the function $\commonBound$ prescribes how many steps to encode: the subformula with the suffix $v$ encodes the computations of $\wpTm$ of length at most $\commonBound(\accLen + |v|)$, where $\accLen + |v|$ is the length of the padded query $\paddedAcceptor v$.

The Cook--Levin theorem represents a computation of a Turing machine $\commonTm$ on an input $\commonInput$ as a tableau whose rows are the successive configurations of the machine and whose columns are the cells of its tape.
The standard encoding $\varphi_{\commonTm, \commonInput, \commonCompLen}$ has one variable for every cell of the tableau and every symbol that the cell can hold, and this variable is true if and only if the cell holds the symbol.
Its clauses state that every cell holds exactly one symbol, that the first row holds the initial configuration of $\commonTm$ on $\commonInput$, that consecutive rows are related by one step of $\commonTm$, and that the accepting state appears in some row.
The input constrains the encoding only through the unit clauses of the first row.
Every other clause depends only on $\commonTm$, the length of the input, and the computation length $\commonCompLen$.

The learning formula requires all of its word problem subformulas to contain the same guessed acceptor, whereas every subformula $\varphi_{\commonTm, \commonInput, \commonCompLen}$ has its own variables for the cells that hold its input.
We therefore present the input of a subformula as a prefix $u'$ of length $\accLen$, which holds the guess, followed by a word $\commonInput$, which holds the word and the output, and leave the cells of the prefix unconstrained.
We write $\varphi_{\commonTm, \accLen, \commonInput, \commonCompLen}$ for the formula that arises from the standard encoding $\varphi_{\commonTm, u'\commonInput, \commonCompLen}$ of the prefixed input $u'\commonInput$, where $u'$ is an arbitrary word of length $\accLen$, by dropping the unit clauses of the first $\accLen$ cells of the first row, which are the cells that hold $u'$.
The result does not depend on $u'$, because the dropped unit clauses are the only clauses that depend on the prefix.
Among the variables of the freed cells, we call those for the symbols of $\accEncAlphPad$ the \emph{input cell variables} $\inputVar^i_\accSymbolVar$, for $i \in [1 \,..\, \accLen]$ and $\accSymbolVar \in \accEncAlphPad$.
The variable $\inputVar^i_\accSymbolVar$ is true if and only if the $i$-th cell of the initial configuration holds $\accSymbolVar$.

A substitution step now changes the input cell variables of every subformula to the shared variables.
Writing $\varphi\,\bigl[\inputVar^i_\accSymbolVar \mapsto \sharedVar^i_\accSymbolVar\bigr]_{i \in [1 \,..\, \accLen],\; \accSymbolVar \in \accEncAlphPad}$ for this simultaneous substitution, we define
\[
  \wpTm(\sharedVar; v) \;\coloneqq\; \varphi_{\wpTm, \accLen, v, \commonBound(\accLen + |v|)}\,\bigl[\inputVar^i_\accSymbolVar \mapsto \sharedVar^i_\accSymbolVar\bigr]_{i \in [1 \,..\, \accLen],\; \accSymbolVar \in \accEncAlphPad}.
\]
The substitution replaces the input cell variables and leaves all other variables of the subformula unchanged.
We take these remaining variables of distinct subformulas to be disjoint and call them private, so two word problem subformulas share no variables besides the shared segment $\sharedVar$.

It remains to prove the property stated above, first for the variant $\varphi_{\commonTm, \accLen, \commonInput, \commonCompLen}$ and then, by the substitution, for $\wpTm(\sharedVar ; v)$ itself.

\begin{lemma}[Fixing the Shared Segment]
  \label{lem:fixing-variables-precise}
  Let $\commonTm$ be a Turing machine, let $\commonInput$ be an input word, let $\accLen, \commonCompLen \in \naturals$, and let $u \in {(\accEncAlphPad)}^{\accLen}$.
  Fix in $\varphi_{\commonTm, \accLen, \commonInput, \commonCompLen}$ every input cell variable $\inputVar^i_\accSymbolVar$ to true if $u_i = \accSymbolVar$ and to false otherwise.
  The resulting formula is satisfiable if and only if $\commonTm$ has an accepting computation of length at most $\commonCompLen$ on the input $u\commonInput$.
  Moreover, $\varphi_{\commonTm, \accLen, \commonInput, \commonCompLen}$ uses $\bigO\bigl(|\enc{\commonTm}| \cdot (\accLen + |\commonInput| + \commonCompLen + 1)^2\bigr)$ variables and has size $|\enc{\commonTm}|^{\bigO(1)} \cdot (\accLen + |\commonInput| + \commonCompLen + 1)^2$.
\end{lemma}
\begin{proof}
  Fixing $\inputVar^i_{u_i}$ to true constrains the $i$-th cell of the first row exactly as a unit clause for the symbol $u_i$ would, and the clause that this cell holds exactly one symbol forces every other variable of the cell to false, in agreement with the fixed values of the remaining input cell variables.
  The first row of the tableau is therefore constrained as in the standard encoding $\varphi_{\commonTm, u\commonInput, \commonCompLen}$, and the two formulas agree on all their other clauses.
  Both claims are hence those of the Cook--Levin theorem for the input $u\commonInput$, whose length is $\accLen + |\commonInput|$.
\end{proof}

Because the substitution is a renaming, fixing the shared variables of $\wpTm(\sharedVar ; v)$ acts as fixing the input cell variables of $\varphi_{\wpTm, \accLen, v, \commonBound(\accLen + |v|)}$, and neither the number of variables nor the size changes.
Applied to the machine $\wpTm$, the input $v$, the computation length $\commonBound(\accLen + |v|)$, and the prefix $u = \paddedAcceptor$, the lemma thus states that fixing the shared variables so that they encode a padded word $\paddedAcceptor$ makes $\wpTm(\sharedVar ; v)$ satisfiable by an assignment of its private variables if and only if $\wpTm$ has an accepting computation of length at most $\commonBound(\accLen + |v|)$ on the query $\paddedAcceptor v$.

\section{Encoding the Learning of Context-Free Grammars}
\label{sec:cfg}

We consider grammars $G = (V, \Sigma, R, S)$ in Chomsky normal form, in which every rule in $R$ is either $A \to B\,C$ with $A, B, C \in V$ or $A \to a$ with $a \in \Sigma$.
Such grammars generate only nonempty words, so we assume that the empty word is not a positive example.

For a fixed number $r$ of rules, the structural variables describe the rules one by one.
A variable $x_{i, A}$, for a rule index $i \in [1\,..\,r]$ and $A \in V$, is true if $A$ is the left-hand side of the $i$-th rule; a variable $y_{i, B, C}$, for $B, C \in V$, is true if its right-hand side is $B\,C$; and a variable $z_{i, a}$, for $a \in \Sigma$, is true if its right-hand side is the terminal $a$.
For every $i$, exactly one variable $x_{i, A}$ and exactly one of the variables $y_{i, B, C}$ and $z_{i, a}$ are true.
We abbreviate $\rho_{A, B, C} \coloneqq \bigvee_{i \le r} (x_{i, A} \land y_{i, B, C})$, which holds if the grammar contains the rule $A \to B\,C$, and $\sigma_{A, a} \coloneqq \bigvee_{i \le r} (x_{i, A} \land z_{i, a})$, which holds if it contains the rule $A \to a$.
The set $V$ is fixed together with $r$; since every rule mentions at most three nonterminals, $|V| = 3r + 1$ loses no grammar with $r$ rules.

The CYK algorithm decides whether $G$ generates a word by computing, for every infix of the word, the set of nonterminals that derive it, from shorter infixes to longer ones.
For every example $\commonExample$, every pair of positions $1 \le j \le j' \le |\commonExample|$, and every $A \in V$, a variable $t^{\commonExample}_{j, j', A}$ is true if $A$ derives the infix $\commonExample_j \cdots \commonExample_{j'}$.
The two cases of the algorithm become two constraints.
A nonterminal derives a single symbol if and only if the grammar contains the matching terminal rule,
\begin{equation}
  \label{eq:cyk-base}
  \bigwedge_{1 \le j \le |\commonExample|} \bigwedge_{A \in V} \bigl( t^{\commonExample}_{j, j, A} \leftrightarrow \sigma_{A, \commonExample_j} \bigr),
\end{equation}
and it derives a longer infix if and only if some binary rule splits the infix into two parts derived by the nonterminals on its right-hand side,
\begin{equation}
  \label{eq:cyk-step}
  \bigwedge_{\substack{1 \le j < j' \le |\commonExample| \\ A \in V}}
  \!\bigl( t^{\commonExample}_{j, j', A} \leftrightarrow
  \bigvee_{\substack{j \le m < j' \\ B, C \in V}}
  \!( \rho_{A, B, C} \land t^{\commonExample}_{j, m, B} \land t^{\commonExample}_{m + 1, j', C} ) \bigr).
\end{equation}
Finally, $t^{\commonExample}_{1, |\commonExample|, S}$ is asserted for a positive example and negated for a negative one.

The structural part has $\bigO(r \cdot (|V|^2 + |\Sigma|))$ variables, and defining $\rho$ and $\sigma$ by auxiliary variables costs $\bigO(r \cdot (|V|^3 + |V| \cdot |\Sigma|))$.
An example $\commonExample$ contributes $\bigO(|\commonExample|^2 \cdot |V|)$ variables, and Constraint~(\ref{eq:cyk-step}) dominates its size with $\bigO(|\commonExample|^3 \cdot |V|^3)$, one term per infix, split point, and triple of nonterminals.
The encoding is thus polynomial in $r$ and in the size of the sample, and its size follows the running time $\bigO(|R| \cdot |\commonExample|^3)$ of CYK.
On a learning instance of size $\instanceLen$, this running time places the word problem in $\cc{DTIME}(\instanceLen^4)$ and CFG learning in $\cc{NTIME}(\instanceLen^5)$ by Theorem~\ref{thm:complexity-transfer}.
The algorithm of \citet{DBLP:journals/jcss/Valiant75}, which replaces $|\commonExample|^3$ by $|\commonExample|^\omega$ for the matrix multiplication exponent $\omega < 2.372$, lowers these bounds to $\cc{DTIME}(\instanceLen^{\omega+1})$ and $\cc{NTIME}(\instanceLen^{\omega+2})$.

\section{Probabilistic Finite Automata}
\label{sec:pfa}

This appendix gives the details for the probabilistic finite automata (PFAs) of Section~\ref{sec:extensions}.

\subsection{Formal Definition}
\label{sec:pfa-class}

A PFA is a 5-tuple $\mathcal{A} = (Q, \Sigma, \{M_\sigma\}_{\sigma \in \Sigma}, \pi_0, F)$, where $Q$ is a finite set of states, $\Sigma$ is the input alphabet, $F \subseteq Q$ is the set of accepting states, $\pi_0 \in [0,1]^{Q}$ is an initial distribution over the states, and each $M_\sigma \in [0,1]^{Q \times Q}$ is a row-stochastic matrix whose entry $M_\sigma(q, q')$ is the probability of moving from $q$ to $q'$ on reading $\sigma$.
Reading $\commonInput = \sigma_1 \cdots \sigma_n$ takes the distribution over the states to $\pi_0 M_{\sigma_1} \cdots M_{\sigma_n}$, and the \emph{weight} of $\commonInput$ is the probability mass that this distribution places on the accepting states,
\[
  \weight{\mathcal{A}}(\commonInput) = \pi_0 M_{\sigma_1} \cdots M_{\sigma_n} \chi_F,
\]
where $\chi_F \in \{0,1\}^{Q}$ is the indicator column vector of $F$.
Together with an acceptance threshold $\accThreshold \in [0,1]$, the automaton accepts $\commonInput$ if and only if $\weight{\mathcal{A}}(\commonInput) \ge \accThreshold$, and the language it recognizes is $\accLang{\mathcal{A}} = \{ \commonInput \in \Sigma^\ast : \weight{\mathcal{A}}(\commonInput) \ge \accThreshold \}$.
We take every entry of $\pi_0$ and of every $M_\sigma$, as well as $\accThreshold$, to be rational, so that the pair of $\mathcal{A}$ and $\accThreshold$ has a finite encoding over $\accEncAlph$.
This pair is one acceptor of the class, and the semantics $\semantics$ maps its encoding to the language $\accLang{\mathcal{A}}$.
The encoding states the entries of $\pi_0$ and of the matrices $M_\sigma$ as binary integers over one common denominator $D$, and gives $\accThreshold$ as a fraction $r/s$.
Bringing entries over a common denominator multiplies their total length by at most the number of entries plus two, so for a fixed state set and a fixed alphabet this convention changes the encoding length by at most a constant factor.

The encoding thus lists $|Q| + |Q|^2 \cdot |\Sigma|$ integers, the denominator $D$, the two integers of $\accThreshold$, and the set $F$, so with $Q$ and $\Sigma$ fixed, the encoding length $\accLen$ is, up to an additive constant, the total number of bits that these integers use.

\begin{table}[ht]
  \centering
  \setlength{\tabcolsep}{2mm}
  \begin{tabular}{@{}lccc@{}}
    \hline
    input         & $\prob(\text{in } q_0)$ & $\weight{\mathcal{A}} = \prob(\text{in } q_1)$ & decision \\
    \hline
    $\varepsilon$ & $1.000$                 & $0.000$                                        & reject   \\
    $a$           & $0.750$                 & $0.250$                                        & reject   \\
    $aa$          & $0.563$                 & $0.438$                                        & reject   \\
    $aaa$         & $0.422$                 & $0.578$                                        & reject   \\
    $aaaa$        & $0.316$                 & $0.684$                                        & accept   \\
    $aaaaa$       & $0.237$                 & $0.763$                                        & accept   \\
    \hline
  \end{tabular}
  \caption{A run of the automaton of Figure~\ref{fig:pfa} with $p = \tfrac14$ and threshold $\accThreshold = \tfrac58 = 0.625$, which together recognize $L_4 = \mathSet{a^n : n \ge 4}$.
    Each symbol moves a quarter of the mass left in $q_0$ into $q_1$, and the weight is the mass in $q_1$.}
  \label{tab:pfa-run}
\end{table}

\subsection{Encoding Length in States and in Bits}
\label{sec:pfa-succinctness}

\citet{DBLP:journals/iandc/Rabin63} showed that a PFA can use far fewer states than an equivalent DFA.
He exhibits one two-state PFA together with a family of thresholds $\accThreshold_1, \accThreshold_2, \ldots$ such that, for every $N$, the smallest DFA recognizing the language that the automaton accepts at $\accThreshold_N$ has at least $N$ states.

Fix the alphabet $\Sigma = \mathSet{a}$ and, for $N \ge 1$, let $L_N = \mathSet{a^n : n \ge N}$.
We assume that the encoding of an automaton lists its states, so that it is at least as long as the number of states.

\begin{proposition}
  \label{prop:pfa-fooling-set}
  For every $N \ge 1$, every NFA recognizing $L_N$ has at least $N + 1$ states, and so does every DFA.
  Consequently, every DFA and every NFA recognizing $L_N$ has an encoding of length $\accLen \in \Omega(N)$.
\end{proposition}

\begin{proof}
  A \emph{fooling set} for a language $L \subseteq \Sigma^\ast$ is a set of pairs $\mathSet{(x_1, y_1), \dots, (x_j, y_j)}$ such that $x_i y_i \in L$ for every $i$, and such that for all $i \ne i'$ at least one of $x_i y_{i'}$ and $x_{i'} y_i$ lies outside $L$.
  Every NFA recognizing $L$ has at least $j$ states~\citep{fooling_set}.
  To see this, fix for every $i$ an accepting run on $x_i y_i$ and let $q_i$ be the state that this run occupies after reading the prefix $x_i$.
  Assume $q_i = q_{i'}$ for some $i \ne i'$.
  Following the run for $x_i$ up to $q_i$ and then the run for $y_{i'}$ from $q_{i'} = q_i$ gives an accepting run on $x_i y_{i'}$, and the symmetric argument gives an accepting run on $x_{i'} y_i$.
  This contradicts the second condition, so the states $q_1, \dots, q_j$ are pairwise distinct and the NFA has at least $j$ states.

  For $L_N$, take the $N + 1$ pairs $(x_i, y_i) = (a^i, a^{N-i})$ with $0 \le i \le N$.
  Every pair satisfies $x_i y_i = a^N \in L_N$.
  For $0 \le i < i' \le N$, the word $x_i y_{i'} = a^{N - (i' - i)}$ has fewer than $N$ symbols and hence lies outside $L_N$.
  These pairs therefore form a fooling set of size $N + 1$, and every NFA recognizing $L_N$ has at least $N + 1$ states.
  Every DFA is an NFA, so the bound holds for DFAs as well, and the automaton that counts symbols up to $N$ has exactly $N + 1$ states and shows that the bound is tight.
  By the assumption on encodings, an automaton with at least $N + 1$ states has an encoding of length at least $N + 1$.
\end{proof}

For every $N \ge 1$, two states suffice for a PFA.
Take $Q = \mathSet{q_0, q_1}$, $\pi_0 = (1, 0)$, $F = \mathSet{q_1}$, and
\[
  M_a = \begin{bmatrix} 1 - p & p \\ 0 & 1 \end{bmatrix}
\]
for a parameter $p \in (0, 1)$, which is the automaton $\mathcal{A}$ in Figure~\ref{fig:pfa}.
The state $q_1$ is absorbing, so the weight $\weight{\mathcal{A}}(a^n) = 1 - (1 - p)^n$ increases strictly in $n$, and Table~\ref{tab:pfa-run} traces this weight for $p = \tfrac14$.
The automaton therefore accepts the words $a^n$ from one length onwards, and the threshold $\accThreshold \coloneqq 1 - (1-p)^N$ gives $\accLang{\mathcal{A}} = L_N$.
In states, this is the gap that Rabin observed, two against $N + 1$.
In bits, the encoding length is decided by the precision that $p$ and $\accThreshold$ require, which the following lemma determines for two values of $p$.

\begin{lemma}
  \label{lem:pfa-threshold}
  Fix $N \ge 2$ and let $\mathcal{A}$ be the automaton of Figure~\ref{fig:pfa} with parameter $p \in (0,1)$.
  A threshold $\accThreshold$ satisfies $\accLang{\mathcal{A}} = L_N$ if and only if
  \[
    \weight{\mathcal{A}}(a^{N-1}) < \accThreshold \le \weight{\mathcal{A}}(a^{N}).
  \]
  \begin{enumerate}
    \item At $p = \tfrac12$, every such threshold has a denominator greater than $2^{N-1}$ in lowest terms.
          Writing it therefore takes more than $N - 1$ bits, and the acceptor has $\accLen \in \Omega(N)$.\label{item:pfa-half}
    \item At $p = \tfrac1N$, some such threshold is an integer multiple of $2^{-m}$ for $m = \lceil \log_2(eN) \rceil$.
          For this threshold and this $p$, both numbers take $\bigO(\log N)$ bits, and the acceptor has $\accLen \in \bigO(\log N)$.\label{item:pfa-oneovern}
  \end{enumerate}
\end{lemma}

\begin{proof}
  As noted above, the weight $\weight{\mathcal{A}}(a^n) = 1 - (1-p)^n$ increases strictly in $n$.
  The automaton accepts $a^n$ if and only if $\weight{\mathcal{A}}(a^n) \ge \accThreshold$, so $\accLang{\mathcal{A}} = L_N$ holds if and only if it accepts $a^N$ and rejects $a^{N-1}$, which are the two stated inequalities.
  Write $I = \bigl(\weight{\mathcal{A}}(a^{N-1}), \weight{\mathcal{A}}(a^{N})\bigr]$ for the interval of the admissible thresholds.
  A threshold $r/s$ in lowest terms takes $\Theta(\log s)$ bits, so the cost of the threshold is set by the smallest denominator that $I$ admits.

  Two elementary facts bound that denominator.
  First, a fraction close to $1$ has a large denominator.
  If $r/s < 1$, then $1 - r/s = (s-r)/s \ge 1/s$, so a fraction that is smaller than $1$ and lies within $\epsilon$ of $1$ has a denominator $s > 1/\epsilon$.
  Second, a wide interval contains a fraction with a small denominator.
  A half-open interval $(l, u]$ of width $w$ contains an integer multiple of $2^{-m}$ whenever $2^{-m} \le w$.
  To see this, let $c \coloneqq \lfloor u \cdot 2^{m} \rfloor$.
  Then $c \, 2^{-m} \le u$ and $c \, 2^{-m} > u - 2^{-m} \ge u - w = l$.

  The position and the width of $I$ are both determined by the mass $(1-p)^{N-1}$ that remains in $q_0$ after $N-1$ symbols.
  The left endpoint
  \[
    \weight{\mathcal{A}}(a^{N-1}) = 1 - (1-p)^{N-1}
  \]
  lies exactly that mass below $1$, and the width
  \[
    \weight{\mathcal{A}}(a^{N}) - \weight{\mathcal{A}}(a^{N-1}) = (1 - p)^{N-1} p
  \]
  is that mass times $p$, the fraction of it that the last symbol carries into $q_1$.
  The two parts of the lemma are the two extremes of this behavior.
  At $p = \tfrac12$ the mass is nearly gone and $I$ is pressed against $1$, so the first fact applies.
  At $p = \tfrac1N$ the mass barely drains and $I$ stays wide, so the second fact applies.

  For Item~\ref{item:pfa-half}, let $p = \tfrac12$.
  The remaining mass is then $2^{-(N-1)}$, so $\weight{\mathcal{A}}(a^{N-1}) = 1 - 2^{-(N-1)}$ and every $\accThreshold \in I$ satisfies both $\accThreshold \le 1 - 2^{-N} < 1$ and $1 - \accThreshold < 2^{-(N-1)}$.
  The first fact with $\epsilon = 2^{-(N-1)}$ gives the denominator $s > 2^{N-1}$, and the binary representation of $s$ therefore takes at least $N$ bits.
  Hence $\accLen \in \Omega(N)$.

  For Item~\ref{item:pfa-oneovern}, let $p = \tfrac1N$.
  Applying $\ln(1 + y) \le y$ to $y = \tfrac{1}{N-1}$ gives $\ln\bigl(1 - \tfrac1N\bigr) \ge -\tfrac{1}{N-1}$ and hence $\bigl(1 - \tfrac1N\bigr)^{N-1} \ge e^{-1}$, so the width of $I$ is
  \[
    \Bigl(1 - \tfrac1N\Bigr)^{N-1} \tfrac1N \;\ge\; \tfrac{1}{eN}.
  \]
  For $m = \lceil \log_2(eN) \rceil$, we have $2^{-m} \le \tfrac{1}{eN}$, which is at most the width of $I$, so the second fact yields an integer multiple of $2^{-m}$ inside $I$.
  This threshold takes $m \in \bigO(\log N)$ bits.
  The parameter $p = \tfrac1N$ is a fraction with denominator $N$ and takes $\bigO(\log N)$ bits as well.
  The automaton has two states, so the whole encoding has length $\accLen \in \bigO(\log N)$.
\end{proof}

At $p = \tfrac1N$ the two-state automaton and its threshold encode $L_N$ in $\bigO(\log N)$ symbols, whereas by Proposition~\ref{prop:pfa-fooling-set} every DFA and every NFA for $L_N$ needs $\Omega(N)$ symbols.
This bound on the PFA is optimal up to a constant factor.
Acceptors for the $N$ distinct languages $L_1, \ldots, L_N$ have pairwise distinct encodings, and there are fewer than $|\accEncAlph|^{\ell+1}$ words of length at most $\ell$, so one of these $N$ acceptors has an encoding of length at least $\log_{|\accEncAlph|} N - 1$.

\subsection{The Word Problem and the Complexity of Learning}
\label{sec:pfa-complexity}

To decide whether $\mathcal{A}$ accepts $\commonInput = \sigma_1 \cdots \sigma_{|\commonInput|}$, form the product $\pi_0 M_{\sigma_1} \cdots M_{\sigma_{|\commonInput|}} \chi_F$ and compare it with $\accThreshold$.
This is one vector-matrix product per symbol of $\commonInput$ in rational arithmetic, followed by one comparison of two rationals.

Write $\hat{\pi}_0 = D \pi_0$ and $\hat{M}_\sigma = D M_\sigma$ for the integer vector and the integer matrices that the encoding states, which gives
\begin{equation}
  \label{eq:pfa-weight-integer}
  \weight{\mathcal{A}}(\commonInput) = \frac{A}{D^{|\commonInput|+1}}
  \quad \text{with} \quad
  A = \hat{\pi}_0 \hat{M}_{\sigma_1} \cdots \hat{M}_{\sigma_{|\commonInput|}} \chi_F,
\end{equation}
and turns the comparison $\weight{\mathcal{A}}(\commonInput) \ge \accThreshold$ into the comparison of the integers $A \cdot s$ and $r \cdot D^{|\commonInput|+1}$.

The word problem also asks whether the prefix $\commonAcceptor$ of a query $\commonAcceptor\#\commonInput\#\commonOutput$ encodes an acceptor of the class at all, and the framework relies on this test (Proposition~\ref{prop:wp-implies-decidability}, Item~\ref{item:decidability-one}).
Beyond parsing the prefix, deciding this requires checking that every row of every $\hat{M}_\sigma$ sums to $D$, that the entries of $\hat{\pi}_0$ sum to $D$, and that $r \le s$, which are iterated additions and comparisons of the stated integers.

We bound the resources that this computation uses on a learning instance $\instance = (\accLen, \posExamples, \negExamples)$ of size $\instanceLen$.
The analysis below uses only that the acceptor has at most $\instanceLen$ states and that every integer in it has at most $\instanceLen$ bits.
A PFA with at most $\instanceLen$ states has transition matrices of dimension at most $\instanceLen$, and every example has length at most $\instanceLen$, so the product in~(\ref{eq:pfa-weight-integer}) multiplies at most $\instanceLen$ of these matrices.
Multiplying two integer matrices adds the bit lengths of their entries and the logarithm of the dimension, so every entry of the product has $\bigO(\instanceLen^2)$ bits, and so do $A$ and $D^{|\commonInput|+1}$.
The computation therefore performs a polynomial number of arithmetic operations on integers of polynomially many bits, and $\WP_{\examplePFA} \in \cc{P}$.
Theorem~\ref{thm:complexity-transfer}, Item~\ref{item:complexity-one}, then places PFA learning in $\cc{NP}$.

The same computation also has small depth, which bounds the memory it needs.
Extend every matrix $\hat{M}_\sigma$ by one row and one column that carry the entry $D$ in the extended diagonal position and $0$ elsewhere.
Prepend the matrix whose first row is $\hat{\pi}_0$ and append the matrix whose first column is $\chi_F$, where these two matrices carry the entry $1$ in the extended diagonal position and $0$ elsewhere.
The product of these at most $|\commonInput| + 2$ integer matrices then has $A$ in its first entry and $D^{|\commonInput|}$ in its last diagonal entry.
Computing it is one instance of iterated integer matrix multiplication, which lies in $\cc{NC}^2$~\citep{cook_taxonomy}, the class of problems decided by logarithmic-space uniform Boolean circuits of polynomial size and depth $\bigO(\log^2 \instanceLen)$.
The comparison of $A \cdot s$ with $r \cdot D^{|\commonInput|+1}$ and the validity checks add multiplications, iterated additions, and comparisons of integers of polynomially many bits, each of which has circuits of polynomial size and depth $\bigO(\log \instanceLen)$.
The word problem therefore has circuits of polynomial size and depth $\bigO(\log^2 \instanceLen)$, that is, $\WP_{\examplePFA} \in \cc{NC}^2$.
Since $\cc{NC}^2 \subseteq \cc{DSPACE}(\log^2 \instanceLen)$~\citep{borodin_circuits}, we obtain $\WP_{\examplePFA} \in \cc{DSPACE}(\log^2 \instanceLen)$, and Theorem~\ref{thm:complexity-transfer}, Item~\ref{item:complexity-two}, places PFA learning in $\cc{NSPACE}(\instanceLen)$.

The time bound also yields a concrete learning algorithm.
A machine that decides $\WP_{\examplePFA}$ in polynomial time has a polynomial bound $\commonBound$ on the length of its computations, so Theorem~\ref{thm:encoding-time} turns every PFA learning instance $\instance$ into a learning formula $\learningFormula_\instance^{\wpTm, \commonBound}$ of size polynomial in $|\instance|$.
This formula encodes the word problem through the computation of that machine.

\end{document}